\documentclass[letterpaper]{article}
\usepackage{aaai2027}
\usepackage[hyphens]{url}
\usepackage{graphicx}
\usepackage{natbib}
\usepackage{caption}
\usepackage{algorithm}
\usepackage{algorithmic}
\usepackage{amsmath}
\usepackage{amssymb}
\usepackage{booktabs}
\usepackage{multirow}
\usepackage{adjustbox}
\usepackage{tcolorbox}
\DeclareCaptionStyle{ruled}{labelfont=normalfont,labelsep=colon,strut=off}
\newtcolorbox{promptbox}[1]{
  title={Example Input Prompt for #1},
  colback=white,
  colframe=black!65,
  colbacktitle=black!65,
  coltitle=white,
  fonttitle=\bfseries\footnotesize,
  fontupper=\footnotesize\raggedright,
  boxrule=0.5pt,
  arc=1mm,
  left=1mm,
  right=1mm,
  top=1mm,
  bottom=1mm
}

\title{Feasibility Before Optimality: Feasibility-Aligned Policy Optimization for End-to-End LLM-Based Combinatorial Optimization}

\author {
    Zikang Yu\textsuperscript{\rm 1},
    Jinbiao Chen\textsuperscript{\rm 2},
    Jiahai Wang\textsuperscript{\rm 1}\corresponding,
    Jianpeng Zhou\textsuperscript{\rm 1}
}
\affiliations {
    \textsuperscript{\rm 1}School of Computer Science and Engineering, Sun Yat-sen University, P.R. China\\
    \textsuperscript{\rm 2}Department of Industrial Systems Engineering and Management, National University of Singapore\\
    yuzk6@mail2.sysu.edu.cn, bill.cjb@nus.edu.sg, wangjiah@mail.sysu.edu.cn, zhoujp7@mail2.sysu.edu.cn
}

\begin{document}

\maketitle

\begin{abstract}

In combinatorial optimization (CO), constraints determine whether a solution is valid, while the objective evaluates quality among valid solutions. Recent work applies Group Relative Policy Optimization (GRPO) to fine-tune large language models (LLMs) to directly generate CO solutions. GRPO derives advantages from rewards normalized within each sampled group, and these advantages largely determine whether sampled solutions are reinforced or suppressed during policy optimization. However, combining feasibility and objective quality into a single reward and normalizing it jointly over feasible and infeasible samples can produce misaligned updates: feasible solutions may receive negative advantages, whereas infeasible ones may receive positive advantages. We propose Feasibility-Aligned Policy Optimization (FAPO), which separates feasible and infeasible samples into two advantage channels. FAPO assigns positive advantages to feasible solutions and negative advantages to infeasible ones, with objective quality and constraint-violation severity controlling their respective magnitudes. For groups with no feasible samples, FAPO further introduces feasible target augmentation, which repairs parseable infeasible outputs into evaluator-verified feasible targets and weights their training losses by structural overlap with the source outputs. Experiments on five NP-hard CO problems using a 7B-parameter LLM show that FAPO improves greedy-decoding feasibility over a matched GRPO baseline on all problems and attains 100\% empirical feasibility on all five evaluated test sets under Best-of-8 decoding, while maintaining competitive objective quality. Code is available at \url{https://github.com/yuzikang0/FAPO}.

\end{abstract}

\section{Introduction}
Combinatorial optimization (CO) problems arise in many real-world decision-making settings, such as logistics~\cite{iranmanesh2026energy}, manufacturing~\cite{zhang2025human}, and healthcare~\cite{lameesa2024role}.
In CO, feasibility determines whether a candidate solution is admissible, while the objective ranks admissible solutions.
For example, a shorter route in the Capacitated Vehicle Routing Problem (CVRP) is unusable if it violates vehicle capacity constraints, while a larger selected vertex set in the Maximum Independent Set (MIS) problem is infeasible if it contains adjacent vertices. Thus, for learned CO solvers, feasibility is not a soft preference on the same footing as objective quality. It is the precondition under which objective optimization becomes practically useful.

Recent work~\cite{ACCORD, DSM} has shown that large language models (LLMs) provide a simple and flexible interface for CO problems: they take a problem instance represented in text as input and directly generate a solution. This paradigm is attractive because it uses a common autoregressive interface across different CO problems and reduces reliance on problem-specific modeling or solver calls at inference time. However, the same end-to-end formulation also exposes a fundamental training challenge. The model must learn feasibility as part of its own output distribution.

Existing LLM-based CO solvers improve feasibility mainly through two routes. The first route is to incorporate feasibility into the training objective. A representative study is LLMCoSolver~\cite{jiang2025llmcosolver}, which applies Group Relative Policy Optimization (GRPO)~\cite{shao2024deepseekmath} using a scalar reward that combines feasibility and objective quality.
For each problem instance, GRPO samples a group of candidate solutions and normalizes their rewards within the group. The resulting advantage serves as the policy-update signal: a positive advantage encourages the model to increase the likelihood of a sampled solution, whereas a negative advantage encourages it to decrease that likelihood. When feasibility and objective quality are compressed into a single reward and normalized jointly across feasible and infeasible samples, however, the advantage sign reflects whether a sample lies above or below the group mean rather than whether it satisfies the constraints. Consequently, a feasible solution with relatively weak objective quality may receive a negative advantage, while an infeasible solution with an above-average composite reward may receive a positive one.
Such advantage-sign misalignment is undesirable because the resulting signals may direct policy updates against the feasibility-before-optimality principle.

The second route is to enforce feasibility after generation. For example, FALCON~\cite{liu2026falcon} uses inference-time repair to ensure feasible outputs. However, this route introduces extra inference overhead and shifts part of the feasibility burden from policy learning to the post-processing stage. It therefore does not by itself ensure that the base policy has internalized feasibility as an end-to-end generation capability. In contrast, this paper focuses on the former route: designing reinforcement learning signals that encourage the policy itself to better internalize feasibility.

To this end, we propose Feasibility-Aligned Policy Optimization (FAPO). First, FAPO partitions sampled solutions into feasible and infeasible channels and computes channel-specific advantages. Feasibility determines the advantage sign (i.e., positive for feasible samples and negative for infeasible ones) while objective quality and constraint-violation severity determine relative magnitudes within the two channels. This preserves within-channel quality information without comparing samples across the hard feasibility boundary. Second, when an entire sampled group is infeasible, sign alignment alone provides only negative feedback and no positive example of a feasible solution. FAPO therefore introduces feasible target augmentation (FTA), which repairs parseable infeasible outputs into evaluator-verified feasible targets and weights their auxiliary training losses according to structural overlap with the source outputs. Targets requiring extensive structural modifications consequently receive less influence. Repair is used only to construct training targets and is not required at inference.

This work makes the following contributions:
\begin{itemize}
\item We identify feasibility–advantage sign misalignment in GRPO with scalarized feasibility–objective rewards, where joint group normalization can suppress feasible samples or reinforce infeasible ones.
\item We introduce FAPO, which combines feasibility-aligned dual-channel advantages with FTA for all-infeasible groups containing repairable outputs.

\item Extensive experiments across five NP-hard CO problems show that FAPO consistently improves feasibility over the GRPO-based baseline under greedy decoding and achieves the strongest overall feasibility among the compared LLM-based methods while maintaining competitive objective quality. With Best-of-8 decoding, FAPO attains 100\% feasibility on all five evaluated problems.

\end{itemize}

\section{Related Work}
\subsection{Neural CO solvers}
Early studies trained neural models with reinforcement learning to solve CO problems \cite{RL16,RL18}, after which attention-based constructive methods gradually became a standard paradigm~\cite{pomo, meng2026pomtvrs, chen2025neural, chen25re, chen2023efficient, chen23, anonymous2025ucpo}.
Recent work in Neural CO solvers has focused on improving generalization, handling complex constraints, and developing more expressive neural architectures. Representative examples include combination-of-experts architectures for cross-problem generalization across CO variants~\cite{yu2026coeks}, construct-and-refine frameworks for efficiently handling complex constraints~\cite{bi2026car}, and anisotropic graph diffusion networks for learning expressive representations of graphs~\cite{shen2026agdn}.
These methods demonstrate the value of learning in CO, but they often rely on problem-specific encoders, decoders, or feasibility masks. LLM-based approaches to CO explore a complementary direction by representing problem instances and solutions as text. This textual formulation provides a common autoregressive modeling framework that can be instantiated separately for different CO problems.

\subsection{LLM-based CO Solver}
Many existing LLM-based CO solvers employ LLMs as auxiliary tools rather than direct solution generators. One line uses LLMs to design algorithms or heuristics~\cite{chu2026paevo, shi2026generalizable, zhang2026an, yu2027cemm}, while another uses them to formulate mathematical models for external solvers~\cite{motwani2026autoor, zhou2026steporlm, chen2026automated, chen2026reinforcement}. Although these methods exploit the coding and reasoning abilities of LLMs, they typically solve CO problems through executable programs or external solver interfaces, which may require users to perform additional debugging and integration.
End-to-end LLM-based solvers for CO avoid such intermediate artifacts by directly mapping a textual instance to a textual solution. LLMCoSolver~\cite{jiang2025llmcosolver} trains an LLM via supervised fine-tuning followed by a GRPO-style reinforcement learning stage, making it the closest end-to-end baseline to our work. FALCON instead addresses feasibility from an inference-time perspective, using grammar-constrained decoding and a feasibility repair layer to enforce feasible outputs~\cite{liu2026falcon}.
Our approach is orthogonal to FALCON's inference-time mechanism. Rather than replacing this, our goal is to design reinforcement learning signals that help the base policy better internalize feasibility during end-to-end generation.

\begin{figure*}[t]
\centering
\includegraphics[width=1\textwidth]{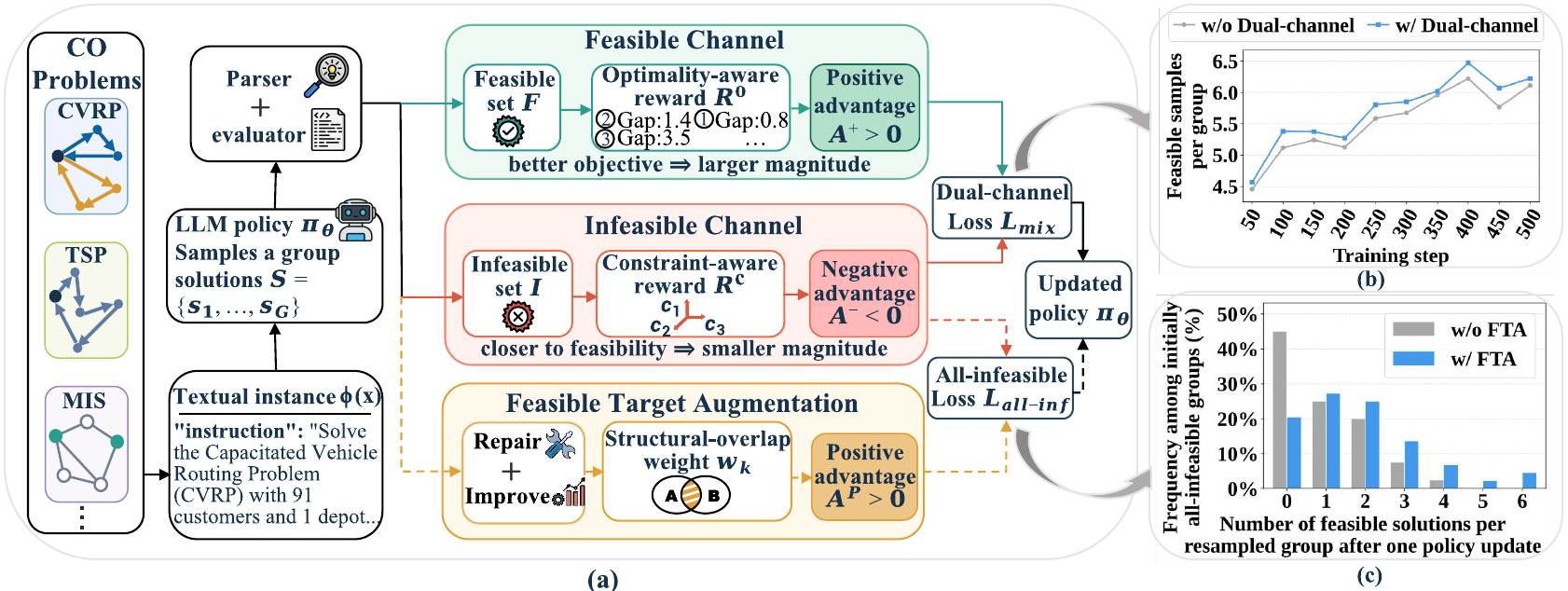}
\caption{Overview and mechanism diagnostics of FAPO.
(a) Overall framework with feasibility-aligned dual-channel advantages and feasible target augmentation (FTA) for all-infeasible groups.
Panels (b) and (c) isolate the two components on CVRP using a common GRPO-style LLMCoSolver baseline that contains neither.
(b) Dual-channel advantages increase the average number of feasible solutions per sampled group throughout training.
(c) For instances with initially all-infeasible groups, distribution of feasible-solution counts in groups resampled after one policy update.}
\label{fig_FAPO}
\end{figure*}
\section{Preliminaries}
\subsection{End-to-End LLM Solvers for CO}

Let \(x=(\mathcal{X}_x,f_x,\mathcal{C}_x)\) denote a CO instance, where \(\mathcal{X}_x\) is the structured solution space, \(f_x\) is the objective function, and \(\mathcal{C}_x=\{c_{x,1},\ldots,c_{x,m}\}\) is a set of constraints with \(c_{x,j}:\mathcal{X}_x\rightarrow\{0,1\}\).
The feasible set is
\(\mathcal{X}_{\mathrm{fea}}(x)=\{y\in\mathcal{X}_x: c_{x,j}(y)=1,\ \forall j\in\{1,\ldots,m\}\}\).
For simplicity, we present the evaluation metrics for minimization problems, where \(y_x^\star\in\mathcal{X}_{\mathrm{fea}}(x)\) denotes the optimal feasible solution that minimizes \(f_x\) over \(\mathcal{X}_{\mathrm{fea}}(x)\).

An end-to-end LLM CO solver takes a textual instance \(\phi(x)\) as input and directly generates a textual solution.
Let \(\pi_\theta\) be an autoregressive LLM policy that samples \(s_x\sim\pi_\theta(\cdot\mid \phi(x))\).
A parser \(\psi_x\) maps parseable generated text into a structured candidate solution \(\hat y_x=\psi_x(s_x)\), while unparseable outputs are treated as infeasible.
Problem-specific input prompts are provided in Appendix~\ref{app:input_prompts}.
For an evaluation set \(\mathcal{D}\), the feasibility rate is
\(
\operatorname{Fea}(\mathcal{D})
=
\frac{1}{|\mathcal{D}|}
\sum_{x\in\mathcal{D}}
\mathbf{1}[\hat y_x\in\mathcal{X}_{\mathrm{fea}}(x)].
\)
Let \(\mathcal{D}_{\mathrm{fea}}=\{x\in\mathcal{D}:\hat y_x\in\mathcal{X}_{\mathrm{fea}}(x)\}\).
The average optimality gap is
\(
\operatorname{Gap}(\mathcal{D})
=
\frac{1}{|\mathcal{D}_{\mathrm{fea}}|}
\sum_{x\in\mathcal{D}_{\mathrm{fea}}}
\frac{f_x(\hat y_x)-f_x(y_x^\star)}
{|f_x(y_x^\star)|}.
\)
These definitions specify the end-to-end generation interface and evaluation metrics used throughout the paper.

\subsection{Group Relative Policy Optimization for CO}

Group relative policy optimization (GRPO) estimates advantages by comparing multiple outputs sampled for the same input, without training a separate value model~\cite{shao2024deepseekmath}. This property is useful for CO because deterministic evaluators can directly score generated solutions. For each textual CO instance \(\phi(x)\), GRPO samples a group of \(G\) textual solutions \(\{s_i\}_{i=1}^{G}\) from the current policy \(\pi_{\theta}\). Following LLMCoSolver~\cite{jiang2025llmcosolver}, the evaluator assigns a scalar reward combining constraint satisfaction and objective quality: $R_i=R_C(y_i)+\alpha R_O(y_i)$, where $R_O(y_i)=\frac{1}{1+\operatorname{gap}(y_i)}$ and \(R_C(y_i)\) is a problem-specific constraint score (see Appendix~\ref{app:task_rewards} for details). GRPO then computes the critic-free advantage estimate
\begin{equation}
A_i =
\Bigl({R_i-\operatorname{mean}(R_{1:G})}\Bigr)/
{\operatorname{std}(R_{1:G})}.
\label{eq:A}
\end{equation}

Let
\(
r_{i,t}(\theta)=
\frac{
\pi_\theta(s_{i,t}\mid \phi(x),s_{i,<t})}{
\pi_{\theta_{\mathrm{old}}}(s_{i,t}\mid \phi(x),s_{i,<t})}
\)
be the token-level policy ratio and
\(\tilde r_{i,t}(\theta)=
\operatorname{clip}(r_{i,t}(\theta),1-\epsilon,1+\epsilon)\).
The clipped per-solution loss is
\begin{equation}
\ell_i(\theta;A_i)
=
-\frac{1}{T_i}
\sum_{t=1}^{T_i}
\left(
\min\!\left\{
r_{i,t}(\theta)A_i,
\tilde r_{i,t}(\theta)A_i
\right\}
-\beta D_{i,t}
\right),
\label{eq:policy_loss}
\end{equation}
where \(T_i\) denotes the sequence length, \(D_{i,t}\) is a token-level Kullback-Leibler (KL) divergence regularizer to a reference policy, and \(\epsilon,\beta>0\) are hyperparameters controlling the clipping radius and regularization strength, respectively.

Let \(\bar R=\operatorname{mean}(R_{1:G})\). For \(\operatorname{std}(R_{1:G})>0\), Eq.~\ref{eq:A} gives
$
\operatorname{sign}(A_i)=\operatorname{sign}(R_i-\bar R).
\label{eq:adv_sign}
$
In Eq.~\ref{eq:policy_loss}, the sign of \(A_i\) provides the main directional signal for policy optimization: a positive advantage tends to increase the likelihood of \(s_i\), whereas a negative advantage tends to decrease it. However, this sign is determined by the composite reward rather than the feasibility status. Consequently, a feasible solution with \(R_i<\bar R\) receives a negative advantage, while an infeasible solution with \(R_i>\bar R\) receives a positive advantage.
Joint normalization can therefore yield advantages whose signs are misaligned with feasibility, which motivates the method introduced next.

\section{Method}
\subsection{Overview}
FAPO implements the feasibility-before-optimality principle through two components.
First, it constructs dual-channel advantages that are positive for feasible solutions and negative for infeasible ones, with their magnitudes determined by objective quality and constraint satisfaction, respectively.
Second, FAPO applies feasible target augmentation (FTA) to groups without feasible samples.
FTA constructs feasible targets from repairable solutions, assigns them positive feasible-channel advantages, and weights their training losses by structural overlap with the source solutions.

Figure~\ref{fig_FAPO} presents an overview of FAPO in (a) and mechanism-level diagnostics of its two main components on CVRP in (b--c). Both diagnostics start from the same GRPO-style LLMCoSolver baseline~\cite{jiang2025llmcosolver}, which contains neither proposed component, and add only dual-channel advantages in (b) and only FTA in (c).
Figure~\ref{fig_FAPO}(b) shows that the dual-channel variant consistently samples a larger average number of feasible solutions per group throughout training. Figure~\ref{fig_FAPO}(c) focuses on all-infeasible groups and compares policies obtained after a single update with and without FTA by resampling the same source instances. With FTA, fewer groups remain all-infeasible, and more groups produce multiple feasible solutions. These diagnostics support the design motivations behind both components, while overall performance is evaluated in the Experiments section.

\subsection{Feasibility-Aligned Dual-Channel Advantages}
\label{sec:dual_channel}
For each problem instance \(x\), the current policy samples a group of textual solutions
\(\mathcal{S}=\{s_1,\ldots,s_G\}\) from \(\pi_\theta(\cdot\mid\phi(x))\).
When \(s_i\) is parseable, the parser returns a structured candidate \(y_i=\psi_x(s_i)\); otherwise \(s_i\) is treated as infeasible.
The evaluator then partitions the sampled solutions into feasible and infeasible
index sets:
\begin{equation}
\mathcal{F}=\{i: s_i \text{ is parseable and } y_i\in
\mathcal{X}_{\mathrm{fea}}(x)\},
\end{equation}
\begin{equation}
\mathcal{I}=\{i: s_i \text{ is unparseable or } y_i\notin
\mathcal{X}_{\mathrm{fea}}(x)\}.
\end{equation}
Rather than comparing all sampled solutions with a single composite reward, FAPO constructs advantages through two conditional channels.
This separation avoids the advantage-sign misalignment that full-group centering may induce across the feasibility boundary, thereby preserving the feasibility-first principle.
Within any nonempty channel \(\mathcal{J}\), let \(r_{\mathcal{J}}=\{r_j:j\in\mathcal{J}\}\).
Following the group-relative normalization used in GRPO, the channel-relative score is
\begin{equation}
\label{eq:channel_standardization}
z_{\mathcal{J}}(r_i)=
\frac{r_i-\operatorname{mean}(r_{\mathcal{J}})}
{\operatorname{std}(r_{\mathcal{J}})+\epsilon},
\end{equation}
where \(\epsilon>0\) provides numerical stability.

\noindent\textbf{Feasible channel.}
This channel considers only feasible solutions and ranks them by objective quality.
For minimization problems, each \(i\in\mathcal{F}\) receives the optimality-aware reward \(R_i^{\mathrm{O}}=1/(\operatorname{Gap}(y_i)+1)\), so lower-cost feasible solutions receive larger rewards.
The feasible channel converts this reward into a positive advantage:
\begin{equation}
\label{eq:feasible_advantage}
\begin{aligned}
A_i^+&=\frac{u_i^+}{\mathbb{E}_{j\in\mathcal{F}}[u_j^+]},
\qquad i\in\mathcal{F},\\
\text{where}\quad
u_i^+&=1+\lambda_{\mathrm{O}}
\left(z_\mathcal{F}(R_i^{\mathrm{O}})-\min_{j\in\mathcal{F}}z_\mathcal{F}(R_j^{\mathrm{O}})\right).
\end{aligned}
\end{equation}

\noindent\textbf{Infeasible channel.}
This channel considers only infeasible solutions and ranks them by a constraint-aware reward \(R_i^{\mathrm{C}}\in[0,1)\), whose value increases with the degree of constraint satisfaction.
Problem-specific rewards are detailed in Appendix~\ref{app:task_rewards}.
The infeasible channel converts this reward into a negative advantage:
\begin{equation}
\label{eq:infeasible_advantage}
\begin{aligned}
A_i^-&=-\frac{u_i^-}{\mathbb{E}_{j\in\mathcal{I}}[u_j^-]},
\qquad i\in\mathcal{I},\\
\text{where}\quad
u_i^-&=1+\lambda_{\mathrm{C}}
\left(\max_{j\in\mathcal{I}}z_\mathcal{I}(R_j^{\mathrm{C}})-z_\mathcal{I}(R_i^{\mathrm{C}})\right).
\end{aligned}
\end{equation}
With \(\lambda_{\mathrm{O}},\lambda_{\mathrm{C}}\ge 0\), the shifted scores satisfy \(u_i^+,u_i^-\ge 1\); hence every feasible solution has a positive advantage and every infeasible solution has a negative advantage.
The mean advantages are \(+1\) and \(-1\) in the feasible and infeasible channels, respectively. Therefore, \(\lambda_{\mathrm{O}}\) and \(\lambda_{\mathrm{C}}\) adjust within-channel contrast without changing the average strength of either channel.
When both feasible and infeasible solutions are present, FAPO averages the loss within each channel before combining them:
\begin{equation}
\label{eq:mix_loss}
\mathcal{L}_{\mathrm{mix}}
=\frac{1}2\Bigl(\mathbb{E}_{i\in\mathcal{F}}\ell_i(\theta;A_i^+)
+\mathbb{E}_{i\in\mathcal{I}}\ell_i(\theta;A_i^-)\Bigr).
\end{equation}
If only one channel is nonempty, its expectation is used directly.
When \(\mathcal{F}=\varnothing\), all sampled solutions receive negative advantages: the update tells the policy what to avoid, but not what a feasible target should look like.

\begin{algorithm}[t]
\caption{FAPO loss construction for one textual instance}
\label{alg:fapo}
{
\begin{algorithmic}[1]
\REQUIRE Textual instance $\phi(x)$, policy $\pi_\theta$, group size $G$
\STATE Sample $\mathcal{S}=\{s_i\}_{i=1}^{G}$ from $\pi_\theta(\cdot\mid\phi(x))$
\STATE Parse and evaluate each $s_i$ to obtain $\mathcal{F}$ and $\mathcal{I}$

\IF{$\mathcal{F}\neq\emptyset$}
    \STATE Compute $A_i^{+}$ for all $i\in\mathcal{F}$
    \IF{$\mathcal{I}\neq\emptyset$}
        \STATE Compute $A_i^{-}$ for all $i\in\mathcal{I}$
    \ENDIF
    \STATE $\mathcal{L}\gets\mathcal{L}_{\mathrm{mix}}$
\ELSE
    \STATE Compute $A_i^{-}$ for all $i\in\mathcal{I}$
    \STATE Construct a candidate feasible target from each repairable solution in $\mathcal{I}$
    \STATE Let $\mathcal{K}$ contain the indices of feasible targets
    \IF{$\mathcal{K}=\emptyset$}
        \STATE $\displaystyle
        \mathcal{L}\gets
        \mathbb{E}_{i\in\mathcal{I}}
        \ell_i(\theta;A_i^{-})$
    \ELSE
        \STATE Compute $A_k^{P}$ for all $k\in\mathcal{K}$
        \STATE Compute structural-overlap weights $\omega_k$
        \STATE $\mathcal{L}\gets\mathcal{L}_{\mathrm{all\text{-}inf}}$
    \ENDIF
\ENDIF
\RETURN $\mathcal{L}$
\end{algorithmic}
}
\end{algorithm}

\begin{table*}[ht]
\centering
\renewcommand{\arraystretch}{0.9}
\resizebox{\textwidth}{!}{%
\begin{tabular}{l cc cc cc cc cc r}
\toprule
\textbf{Method}
& \multicolumn{2}{c}{\textbf{TSP}}
& \multicolumn{2}{c}{\textbf{OP}}
& \multicolumn{2}{c}{\textbf{CVRP}}
& \multicolumn{2}{c}{\textbf{MIS}}
& \multicolumn{2}{c}{\textbf{MVC}}
& \multicolumn{1}{c}{\textbf{Avg.}} \\
\cmidrule(lr){2-3}
\cmidrule(lr){4-5}
\cmidrule(lr){6-7}
\cmidrule(lr){8-9}
\cmidrule(lr){10-11}
& \textbf{fea.} & \textbf{opt.}
& \textbf{fea.} & \textbf{opt.}
& \textbf{fea.} & \textbf{opt.}
& \textbf{fea.} & \textbf{opt.}
& \textbf{fea.} & \textbf{opt.}
& \multicolumn{1}{c}{\textbf{Time}} \\
\midrule
\multicolumn{12}{l}{\textit{General LLM prompting}\(^{\#}\)}\\
GPT-4o          & 39\% & 33.79\%$_{\pm16.6}$ & 59\% & 55.19\%$_{\pm15.7}$ & 15\% & 76.62\%$_{\pm7.9}$  & 8\%  & 11.70\%$_{\pm11.8}$ & 6\%  & 16.67\%$_{\pm7.0}$  & \(5.3\,\mathrm{s}\) \\
GPT-4o-mini     & 28\% & 53.38\%$_{\pm21.5}$ & 80\% & 70.70\%$_{\pm10.3}$ & 3\%  & 68.10\%$_{\pm10.5}$ & 1\%  & 0.00\%$_{\pm0}$     & 3\%  & 29.52\%$_{\pm9.7}$  & \(4.5\,\mathrm{s}\) \\
Claude-Sonnet   & 66\% & 24.53\%$_{\pm10.7}$ & 49\% & 34.62\%$_{\pm14.1}$ & 30\% & 38.34\%$_{\pm15.9}$ & 13\% & 12.51\%$_{\pm12.5}$ & 2\%  & 6.25\%$_{\pm6.3}$   & \(5.4\,\mathrm{s}\) \\
Claude-Haiku    & 45\% & 38.60\%$_{\pm16.9}$ & 26\% & 51.26\%$_{\pm14.9}$ & 4\%  & 61.48\%$_{\pm12.1}$ & 2\%  & 23.33\%$_{\pm6.7}$  & 6\%  & 43.01\%$_{\pm23.3}$ & \(5.1\,\mathrm{s}\) \\
DeepSeek-V3     & 73\% & 35.75\%$_{\pm15.4}$ & 50\% & 46.10\%$_{\pm13.4}$ & 21\% & 58.22\%$_{\pm26.8}$ & 5\%  & 12.05\%$_{\pm12.9}$ & 15\% & 37.15\%$_{\pm24.8}$ & \(26.4\,\mathrm{s}\) \\
Llama3.3-70B    & 50\% & 69.08\%$_{\pm31.4}$ & 27\% & 48.98\%$_{\pm14.6}$ & 31\% & 97.31\%$_{\pm69.3}$ & 8\%  & 37.12\%$_{\pm29.5}$ & 20\% & 22.86\%$_{\pm13.6}$ & \(2.1\,\mathrm{s}\) \\
Qwen2.5-72B     & 20\% & 36.89\%$_{\pm34.6}$ & 32\% & 49.36\%$_{\pm16.6}$ & 61\% & 180.91\%$_{\pm105}$ & 14\% & 29.56\%$_{\pm16.2}$ & 5\%  & 63.20\%$_{\pm30.4}$ & \(12.5\,\mathrm{s}\) \\
\midrule
\multicolumn{12}{l}{\textit{Reasoning LLM prompting:}\(^{\#}\)}\\
GPT-o3-mini      & 91\% & 306\%$_{\pm258}$     & 8\%  & 43.93\%$_{\pm11.5}$ & 50\% & 139\%$_{\pm39.7}$    & 66\% & 9.23\%$_{\pm8.4}$   & 33\% & 2.98\%$_{\pm5.5}$  & \(1.4\,\mathrm{min}\) \\
GPT-o1           & 54\% & 276\%$_{\pm242}$     & 31\% & 40.90\%$_{\pm16.3}$ & 24\% & 154\%$_{\pm117}$     & 82\% & 8.03\%$_{\pm12.9}$  & 47\% & 3.58\%$_{\pm5.9}$  & \(3.2\,\mathrm{min}\) \\
DeepSeek-R1      & 48\% & 70.99\%$_{\pm23.1}$ & 60\% & 40.54\%$_{\pm13.7}$ & 26\% & 30.46\%$_{\pm18.1}$ & 41\% & 1.60\%$_{\pm3.6}$   & 38\% & 4.17\%$_{\pm6.3}$  & \(6.5\,\mathrm{min}\) \\
\midrule
\multicolumn{12}{l}{\textit{Prompt Optimization}\(^{\#}\)}\\
OPRO              & 83\% & 35.98\%$_{\pm3.6}$  & 85\% & 53.96\%$_{\pm14.3}$ & 21\% & 37.03\%$_{\pm18.3}$ & 7\%  & 5.95\%$_{\pm7.3}$   & 9\%  & 41.67\%$_{\pm16.9}$ & \(2.1\,\mathrm{min}\) \\
LMEA              & 77\% & 265\%$_{\pm131}$    & 48\% & 66.18\%$_{\pm10.5}$ & 24\% & 61.24\%$_{\pm19.0}$ & 5\%  & 25.0\%$_{\pm14.2}$  & 13\% & 34.22\%$_{\pm16.3}$ & \(5.3\,\mathrm{min}\) \\
PHP               & 84\% & 33.84\%$_{\pm14.6}$& 43\% & 36.08\%$_{\pm15.1}$ & 33\% & 58.11\%$_{\pm26.4}$ & 5\%  & 11.67\%$_{\pm9.1}$  & 13\% & 19.84\%$_{\pm10.01}$& \(1.6\,\mathrm{min}\) \\
SGE               & 98\% & 29.66\%$_{\pm43.3}$& 93\% & 24.49\%$_{\pm38.4}$ & 84\% & 36.14\%$_{\pm59.2}$ & 92\% & 3.62\%$_{\pm7.6}$   & 94\% & 3.83\%$_{\pm7.4}$   & \(3.6\,\mathrm{min}\) \\
\midrule
\multicolumn{12}{l}{\textit{End-to-End LLM Solvers}}\\
LLMCoSolver (Greedy)       & 92\%  & 2.22\%$_{\pm1.9}$ & 95.67\%  & \textbf{4.43\%$_{\pm2.8}$} & 79.67\%  & 8.99\%$_{\pm6.4}$ & 88\%  & \textbf{2.03\%$_{\pm4.4}$} & 97.67\%  & 2.48\%$_{\pm3.2}$ & 8.7s \\
FAPO (Greedy)        & \textbf{94\%}  & \textbf{2.14\%$_{\pm1.8}$} & \textbf{98.67\%}  & 5.13\%$_{\pm3.2}$ & \textbf{85.33\%}  & \textbf{8.52\%$_{\pm6.1}$} & \textbf{92.67\%}  & 2.96\%$_{\pm5.6}$ & \textbf{98.67\%}  & \textbf{2.34\%$_{\pm3.4}$} & 8.6s \\
\cmidrule(lr){1-1}
LLMCoSolver (Best-of-\(8\)) & 100\% & 1.34\%$_{\pm1.0}$ & 100\% & \textbf{2.37\%$_{\pm1.9}$} & 99\%  & 4.52\%$_{\pm3.1}$ & 93\%  & \textbf{1.6\%$_{\pm3.7}$} & 100\% & 1.51\%$_{\pm2.1}$ & \(19.2\,\mathrm{s}\) \\
FAPO (Best-of-\(8\))  & \textbf{100}\% & \textbf{1.18\%$_{\pm1.0}$} & \textbf{100\%} & 2.93\%$_{\pm2.2}$ & \textbf{100\%} & \textbf{4.32\%$_{\pm3.1}$} & \textbf{100\%} & 2.83\%$_{\pm5.6}$ & \textbf{100\%} & \textbf{1.38\%$_{\pm2.3}$} & \(19\,\mathrm{s}\) \\
\bottomrule
\end{tabular}%
}
\caption{Evaluation results of all methods across five CO problems. The best results of end-to-end LLM solvers are shown in bold. \#: Results are adopted from LLMCoSolver~\cite{jiang2025llmcosolver}.}
\label{tab:main}
\end{table*}

\subsection{Feasible Target Augmentation}

To provide this missing positive signal, FTA augments the negative-only update with additional feasible training targets constructed from repairable generated solutions.
For each parseable infeasible textual solution \(s_k\) with a repairable structured candidate \(y_k=\psi_x(s_k)\), FAPO constructs
\begin{equation}
\label{eq:projection_operator}
    \bar y_k=\operatorname{Improve}_x(\operatorname{Repair}_x(y_k)).
\end{equation}
Repair enforces all constraints, while \(\operatorname{Improve}\) applies a lightweight local move only when feasibility is preserved and objective quality improves.
A candidate target is retained only when the evaluator verifies \(\bar y_k\in\mathcal{X}_{\mathrm{fea}}(x)\).
Let \(\mathcal{K}\) denote the set of indices \(k\) for which the constructed target passes this feasibility check.
Each retained target is serialized into a textual candidate \(\bar s_k=\operatorname{Serialize}_x(\bar y_k)\) as an additional training signal.
Further details of the problem-specific repair and improvement procedures are provided in Appendix~\ref{app:target_construction}.

For minimization problems, its optimality-aware reward is \(R_k^{\mathrm{O},P}=1/(\operatorname{Gap}(\bar y_k)+1)\).
We obtain \(A_k^P>0\) by applying the feasible-channel transform in Eq.~\eqref{eq:feasible_advantage} over \(\mathcal{K}\), with \(R_k^{\mathrm{O},P}\) replacing \(R_i^{\mathrm{O}}\).
Since the constructed targets are not sampled directly from the policy, FAPO heuristically weights their loss contributions by structural overlap with the corresponding source candidates. Let \(T(y)\) denote the problem structure used for comparison: the edge multiset for routing problems and the selected vertex set for graph problems. The structural-overlap score between \(y\) and \(\bar y\) is computed as
\begin{equation}
\label{eq:structural_overlap}
\kappa(y,\bar y)=
\frac{1+|T(y)\cap T(\bar y)|}
{1+|T(y)\cup T(\bar y)|}.
\end{equation}
Each retained target is then assigned the normalized loss weight \(\omega_k=\frac{\sqrt{\kappa(y_k,\bar y_k)}}{\sum_{j\in\mathcal{K}}\sqrt{\kappa(y_j,\bar y_j)}}\). Thus, targets that preserve more of the policy-generated structure receive greater relative influence in the feasible-target loss.

For each \(k\in\mathcal{K}\), let \(\ell_k^P(\theta;A_k^P)\) denote the policy loss computed on the feasible target sequence \(\bar s_k\) with advantage \(A_k^P\), following the feasible-channel formulation in Section~\ref{sec:dual_channel}.
If \(\mathcal{K}=\varnothing\), FAPO falls back to \(\mathbb{E}_{i\in\mathcal{I}}\ell_i(\theta;A_i^-)\).
Otherwise, we combine the infeasible-sample loss and the feasible-target loss analogously to Eq.~\eqref{eq:mix_loss}:

\begin{equation}
\label{eq:all_infeasible_loss}
\mathcal{L}_{\mathrm{all\mbox{-}inf}}
=
\frac{1}2\Bigl(\mathbb{E}_{i\in\mathcal{I}}\ell_i(\theta;A_i^-)
+
\sum_{k\in\mathcal{K}}\omega_k\ell_k^P(\theta;A_k^P)\Bigr).
\end{equation}
The first term discourages generated infeasible solutions, while the second reinforces feasible targets and gives greater influence to targets that preserve more of the generated structure.
Algorithm~\ref{alg:fapo} summarizes the overall training flow.

\begin{table*}[t]
\centering
\renewcommand{\arraystretch}{0.89}
\resizebox{\textwidth}{!}{%
\begin{tabular}{llcccccccccccc}
\toprule
& & \multicolumn{4}{c}{Small (10--30 nodes)}
& \multicolumn{4}{c}{Medium (40--60 nodes)}
& \multicolumn{4}{c}{Large (70--100 nodes)}\\
\cmidrule(r){3-6}\cmidrule(r){7-10}\cmidrule(r){11-14}
Problem & Method
& Gap$\downarrow$ & Gap@1$\uparrow$ & Gap@5$\uparrow$ & Gap@10$\uparrow$
& Gap$\downarrow$ & Gap@1$\uparrow$ & Gap@5$\uparrow$ & Gap@10$\uparrow$
& Gap$\downarrow$ & Gap@1$\uparrow$ & Gap@5$\uparrow$ & Gap@10$\uparrow$\\
\midrule
TSP & OR-Tools    & 0.82\% & 76\% & 96\% & 99\%  & 2.59\% & 28\% & 86\% & 99\%  & 3.59\% & 12\% & 80\% & 99\% \\
    & NN          & 19.36\% & 3\% & 5\% & 19\%   & 24.13\% & 0\% & 0\% & 1\%    & 26.19\% & 0\% & 0\% & 2\% \\
    & FI          & 2.27\% & 51\% & 82\% & 96\%  & 4.41\% & 8\% & 64\% & 95\%   & 4.86\% & 2\% & 53\% & 99\% \\
    & ACO         & 1.98\% & 48\% & 88\% & 100\% & 17.98\% & 0\% & 1\% & 6\%    & 36.69\% & 0\% & 0\% & 0\% \\
    & LLMCoSolver & 0.42\% & 88\% & 100\% & 100\% & 0.69\% & 77\% & 100\% & 100\% & 1.52\% & 26\% & 100\% & 100\% \\
    & FAPO   & 0.42\% & 88\% & 100\% & 100\% & 0.66\% & 80\% & 100\% & 100\% & 1.41\% & 31\% & 100\% & 100\% \\
\midrule
OP  & Greedy      & 16.06\% & 4\% & 8\% & 25\%   & 18.91\% & 0\% & 0\% & 5\%    & 20.30\% & 0\% & 0\% & 3\% \\
    & GI          & 9.07\% & 20\% & 37\% & 63\%  & 11.91\% & 0\% & 12\% & 51\%  & 13.63\% & 0\% & 7\% & 32\% \\
    & Tsili       & 3.85\% & 21\% & 68\% & 96\%  & 9.54\% & 0\% & 2\% & 55\%    & 13.80\% & 0\% & 0\% & 8\% \\
    & ACO         & 3.49\% & 30\% & 76\% & 94\%  & 6.24\% & 1\% & 35\% & 89\%   & 7.95\% & 0\% & 15\% & 74\% \\
    & LLMCoSolver & 2.02\% & 48\% & 84\% & 100\% & 2.29\% & 25\% & 93\% & 100\% & 2.41\% & 12\% & 95\% & 100\% \\
    & FAPO   & 2.80\% & 43\% & 78\% & 94\%  & 3.04\% & 10\% & 83\% & 98\%  & 2.81\% & 12\% & 90\% & 100\% \\
\midrule
CVRP & OR-Tools   & 3.60\% & 45\% & 69\% & 93\%  & 7.87\% & 3\% & 24\% & 72\%   & 8.84\% & 0\% & 15\% & 71\% \\
     & Sweep      & 18.36\% & 8\% & 18\% & 32\% & 20.59\% & 0\% & 1\% & 8\%    & 22.07\% & 0\% & 0\% & 3\% \\
     & PS         & 3.95\% & 24\% & 72\% & 93\% & 5.67\% & 2\% & 50\% & 89\%   & 6.12\% & 0\% & 41\% & 89\% \\
     & ACO        & 2.52\% & 44\% & 81\% & 96\% & 17.07\% & 0\% & 2\% & 14\%   & 29.49\% & 0\% & 0\% & 0\% \\
     & LLMCoSolver & 2.08\% & 54\% & 89\% & 97\% & 4.32\% & 8\% & 63\% & 96\%  & 6.86\% & 0\% & 19\% & 87\% \\
     & FAPO  & 2.10\% & 54\% & 85\% & 97\% & 3.98\% & 12\% & 65\% & 99\% & 6.79\% & 0\% & 24\% & 87\% \\
\midrule
MIS & Degree      & 5.89\% & 57\% & 57\% & 67\%  & 7.52\% & 32\% & 42\% & 64\%  & 9.61\% & 20\% & 33\% & 59\% \\
    & Greedy      & 2.56\% & 84\% & 84\% & 86\%  & 2.79\% & 67\% & 71\% & 90\%  & 3.36\% & 53\% & 60\% & 83\% \\
    & LLMCoSolver & 0.65\% & 95\% & 95\% & 95\%  & 1.91\% & 75\% & 81\% & 92\%  & 3.40\% & 45\% & 55\% & 70\% \\
    & FAPO   & 0.82\% & 94\% & 94\% & 94\%  & 1.86\% & 78\% & 81\% & 92\%  & 5.97\% & 45\% & 55\% & 70\% \\
\midrule
MVC & Approx      & 49.79\% & 0\% & 0\% & 0\%    & 39.21\% & 0\% & 0\% & 0\%    & 35.35\% & 0\% & 0\% & 0\% \\
    & Greedy      & 2.80\% & 71\% & 72\% & 89\%  & 2.62\% & 44\% & 79\% & 99\%  & 2.21\% & 33\% & 89\% & 100\% \\
    & Degree      & 3.53\% & 63\% & 63\% & 86\%  & 2.78\% & 44\% & 78\% & 98\%  & 2.63\% & 26\% & 83\% & 99\% \\
    & LLMCoSolver & 0.49\% & 94\% & 94\% & 99\%  & 1.30\% & 67\% & 90\% & 100\% & 2.52\% & 35\% & 84\% & 100\% \\
    & FAPO   & 0.49\% & 94\% & 94\% & 99\%  & 1.17\% & 70\% & 92\% & 100\% & 2.49\% & 36\% & 85\% & 100\% \\
\bottomrule
\end{tabular}%
}
\caption{Comparison of FAPO with domain-specific baselines across different problem scales. Results for all domain-specific baselines are adopted from LLMCoSolver~\cite{jiang2025llmcosolver}.}
\label{tab:scale}
\end{table*}

\section{Experiments}

This section presents extensive experiments on five CO problems: the Traveling Salesman Problem (TSP), Orienteering Problem (OP), Capacitated Vehicle Routing Problem (CVRP), Maximum Independent Set (MIS), and Minimum Vertex Cover (MVC).
We aim to answer the following research questions:
\textbf{Q1.} Can FAPO achieve the highest feasibility rates while maintaining competitive optimality gaps?
\textbf{Q2.} Are both components of FAPO effective?
\textbf{Q3.} Can FAPO generalize to unseen benchmark instances?

\noindent\textbf{Baselines.}
FAPO is evaluated against four categories of LLM-based methods.
\textit{General LLM prompting:} GPT-4o, GPT-4o-mini, Claude-3.7-Sonnet-20250219, Claude-3.5-Haiku, DeepSeek-V3-671B, LLaMA-3.3-70B, and Qwen2.5-72B.
\textit{Reasoning LLM prompting:} GPT-o3-mini, GPT-o1, and DeepSeek-R1.
\textit{Prompt optimization:} OPRO~\cite{OPRO}, LMEA~\cite{LMEA}, PHP~\cite{PHP}, and SGE~\cite{SGE}.
\textit{End-to-end LLM solver:} LLMCoSolver~\cite{jiang2025llmcosolver}, which provides the most direct comparison with FAPO.

\noindent\textbf{Training Setup.}
Following LLMCoSolver, we train a separate Qwen2.5-7B end-to-end solver for each problem using the corresponding released training data~\cite{jiang2025llmcosolver}.
Problem-specific supervised fine-tuning (SFT) precedes reinforcement learning (RL), with the corresponding SFT checkpoint serving as the RL initialization.
For both LLMCoSolver and FAPO, we run the reinforcement learning stage with three different random seeds, and the corresponding results in Table~\ref{tab:main} are averaged over the three runs.
For training efficiency, we use the Unsloth framework~\cite{han2023unsloth} with LoRA fine-tuning~\cite{hu2022lora}.
SFT runs use an NVIDIA H800 GPU with an Intel Xeon Platinum 8458P CPU, while RL runs use an NVIDIA A40 GPU with an Intel Core i5-7500 CPU.
Detailed training configurations are provided in Appendix~\ref{app:training_details}.

\noindent\textbf{Inference \& Metrics.}
All test datasets used in this work are provided by LLMCoSolver for the five problems, and its evaluation protocol is followed throughout.
Single-generation inference uses greedy decoding with temperature \(0\).
Best-of-\(N\) inference uses \(N=8\) and top-\(p\) sampling with \(p=0.7\); it selects the best objective among feasible candidates, and an instance with no feasible candidate is counted as infeasible.
Evaluation metrics include feasibility rate, average optimality gap over feasible solutions, and average solving time.

\subsection{Main Results (Q1)}
\paragraph{Comparison with LLM-based methods.}
Table~\ref{tab:main} compares FAPO with the four baseline families based on LLM.
\noindent\textbf{Feasibility.}
Across the different baseline families, FAPO achieves the highest feasibility.
General-purpose and reasoning models often fail to reliably generate feasible solutions, whereas prompt optimization strategies improve feasibility on some problems at the cost of substantially larger gaps and longer inference.
The end-to-end baseline LLMCoSolver already attains high feasibility rates on several problems after RL.
Nevertheless, FAPO improves feasibility over LLMCoSolver on every problem by using a dual-channel advantage scheme to align the assigned advantage signs with the feasible/infeasible status of each solution, while providing additional positive guidance for all-infeasible groups.
Specifically, under greedy decoding, FAPO delivers substantial feasibility gains over LLMCoSolver, including improvements of 5.66 percentage points on CVRP and 4.67 percentage points on MIS, while achieving \(98.67\%\) feasibility on OP and MVC.
With Best-of-\(8\) decoding, FAPO reaches \(100\%\) feasibility on all five problems, including CVRP and MIS, where LLMCoSolver still fails to solve some test instances.

\noindent\textbf{Objective quality.}
Results for several baselines show that relatively high feasibility can be accompanied by substantially poorer objective quality.
In contrast, FAPO achieves the lowest gaps among all compared methods on TSP, CVRP, and MVC.
On OP and MIS, its higher feasibility is accompanied by larger optimality gaps than LLMCoSolver, reflecting a trade-off between feasible generation and objective refinement. Nevertheless, FAPO remains among the top three methods in objective quality on both problems.
These results are consistent with the feasibility-first goal of FAPO: improving feasibility while preserving competitive objective quality. DeepSeek-R1 further shows that strong objective quality alone does not constitute a reliable solver: on MIS, it achieves an optimality gap of only 1.6\%, yet its feasibility rate is just 41\% and inference takes several minutes.

\noindent\textbf{Comparison with domain-specific methods.}
We compare FAPO's Best-of-\(8\) results with domain-specific methods (see Appendix~\ref{app:domain_baselines} for details) on small (10--30 nodes), medium (40--60), and large (70--100) instances. Gap@\(K\) denotes the fraction of instances with a gap below \(K\%\); lower Gap and higher Gap@\(K\) are better.
As shown in the Table~\ref{tab:scale}, FAPO outperforms simple domain-specific algorithms, and the performance improvement is most significant on small and medium instances, where it achieves the lowest Gap in all 10 settings and the best or tied-best Gap@\(K\) in 29 of 30 comparisons. This demonstrates FAPO's potential to compete with domain-specific methods across diverse CO tasks.

\subsection{Ablation and Mechanism Analysis (Q2)}

To isolate the contribution of each design choice, Table~\ref{tab:ablation} compares full FAPO with three ablations and the LLMCoSolver baseline on CVRP using the same training setup and greedy-decoding evaluation. The ablations remove dual-channel advantages, remove FTA, or replace structural-overlap weights with uniform weights, respectively.

\begin{table}[b]
\centering
\renewcommand{\arraystretch}{0.9}
\begin{adjustbox}{max width=\columnwidth}
\begin{tabular}{@{}lcc@{}}
\toprule
Method & Feas.\(\uparrow\) & Gap\(\downarrow\) \\
\midrule
LLMCoSolver & 79.67\% & 8.99\% \\
FAPO w/o dual-channel advantages & 80.33\% & 8.71\% \\
FAPO w/o FTA & 83.00\% & 9.08\% \\
FAPO w/ uniform FTA weights & 81.33\% & 8.63\% \\
FAPO & \textbf{85.33\%} & \textbf{8.52\%} \\
\bottomrule
\end{tabular}
\end{adjustbox}
\caption{Component ablation on CVRP (greedy decoding).}
\label{tab:ablation}
\end{table}

Full FAPO achieves the highest feasibility and the lowest gap. Removing dual-channel advantages or FTA reduces feasibility by 5.00 and 2.33 percentage points, respectively, supporting their complementary roles. The dual-channel scheme ensures positive advantages for feasible solutions and negative advantages for infeasible ones, while FTA provides feasible targets for all-infeasible groups. Using uniform FTA weights reduces feasibility, suggesting that structural overlap is a useful signal for weighting repaired targets.

\begin{figure}[t]
\centering
\includegraphics[width=0.95\columnwidth]{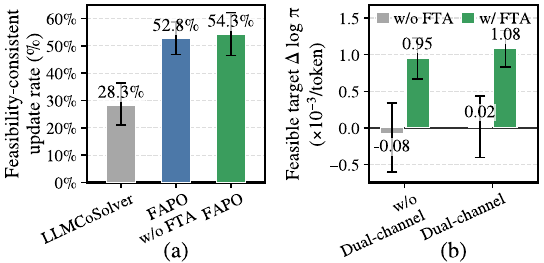}
\caption{One-step update diagnostics on CVRP. (a) Feasibility-consistent update rate. (b) Weighted mean \(\Delta\log\pi\) on repaired feasible targets. Error bars show 95\% batch-bootstrap CIs.}
\label{fig:mechanism_diagnostics}
\end{figure}

To test whether the dual-channel advantages drive feasibility-consistent updates and FTA raises repaired-target likelihood, we form 20 CVRP rollout batches by sampling solutions from the SFT policy. For each batch, every method starts from the same SFT parameters and performs one update. We then compute each evaluated sequence's per-token log-likelihood change,
\(\Delta\log\pi=[\log\pi_{\mathrm{after}}(s\mid x)-\log\pi_{\mathrm{before}}(s\mid x)]/|s|\).
Panel (a) evaluates the subset of sampled solutions exhibiting advantage-sign misalignment under LLMCoSolver. We call an update feasibility-consistent for a sequence if
\(\Delta\log\pi>0\) when the sequence is feasible and
\(\Delta\log\pi<0\) when it is infeasible. Panel (b) evaluates the same fixed repaired feasible targets from all-infeasible groups; only FTA variants include them in the update.

\noindent\textbf{Feasibility-consistent updates.}
Figure~\ref{fig:mechanism_diagnostics}(a) shows that FAPO w/o FTA and FAPO raise the feasibility-consistent update rate from LLMCoSolver's 28.3\% to 52.8\% and 54.3\% (paired gains: 24.5 and 26.0 points), indicating that dual-channel advantages more often produce feasibility-consistent likelihood changes on sampled solutions.

\noindent\textbf{FTA effect on repaired targets.}
Figure~\ref{fig:mechanism_diagnostics}(b) shows that adding FTA raises mean target \(\Delta\log\pi\) by \(1.03\times10^{-3}\)/token without dual-channel advantages and \(1.06\times10^{-3}\)/token with them. Thus, FTA makes repaired feasible targets more likely after one update.

\subsection{Benchmark Generalization (Q3)}
To assess generalization, we follow LLMCoSolver and evaluate FAPO on five TSPLIB instances~\cite{reinelt1991tsplib}. The comparison additionally includes three LLM-based heuristic-discovery methods: AEL~\cite{AEL}, ReEvo~\cite{ReEvo}, and MCTS-AHD~\cite{MCTS-AHD}.
As shown in Table~\ref{tab:tsplib}, FAPO achieves the lowest gap on all five instances and reduces the average gap of LLMCoSolver from \(2.11\%\) to \(1.78\%\). It also substantially outperforms all three heuristic-discovery methods and attains a zero gap on st70. These consistent improvements suggest FAPO's potential to generalize to unseen benchmark instances. Additional comparisons with LLMCoSolver on CVRPLib are reported in Appendix~\ref{app:cvrplib}.

\begin{table}[ht]
\centering
\renewcommand{\arraystretch}{0.9}
\resizebox{\columnwidth}{!}{%
\begin{tabular}{lccccc}
\toprule
Instance & AEL\(^{\#}\) & ReEvo\(^{\#}\) & \shortstack{MCTS-\\AHD\(^{\#}\)} & \shortstack{LLMCo-\\Solver} & FAPO \\
\midrule
eil51    & 10.84\% & 6.50\%  & 15.98\% & 2.51\% & \textbf{2.37\%} \\
berlin52 & 12.91\% & 17.99\% & 7.08\%  & 3.21\% & \textbf{3.19\%} \\
st70     & 4.10\%  & 6.42\%  & 15.45\% & 0.11\% & \textbf{0.00\%} \\
eil76    & 10.26\% & 7.34\%  & 12.46\% & 2.01\% & \textbf{1.12\%} \\
pr76     & 9.06\%  & 12.17\% & 10.41\% & 2.69\% & \textbf{2.21\%} \\
\midrule
Average Gap & 9.43\% & 10.08\% & 12.28\% & 2.11\% & \textbf{1.78\%} \\
\bottomrule
\end{tabular}
}
\caption{Optimality gaps (\%) on five TSPLIB instances. \(\#\): Results are adopted from LLMCoSolver~\cite{jiang2025llmcosolver}.}
\label{tab:tsplib}
\end{table}

\subsection{Sensitivity Analysis}
\begin{figure}[ht]
\centering
\includegraphics[width=0.90\columnwidth]{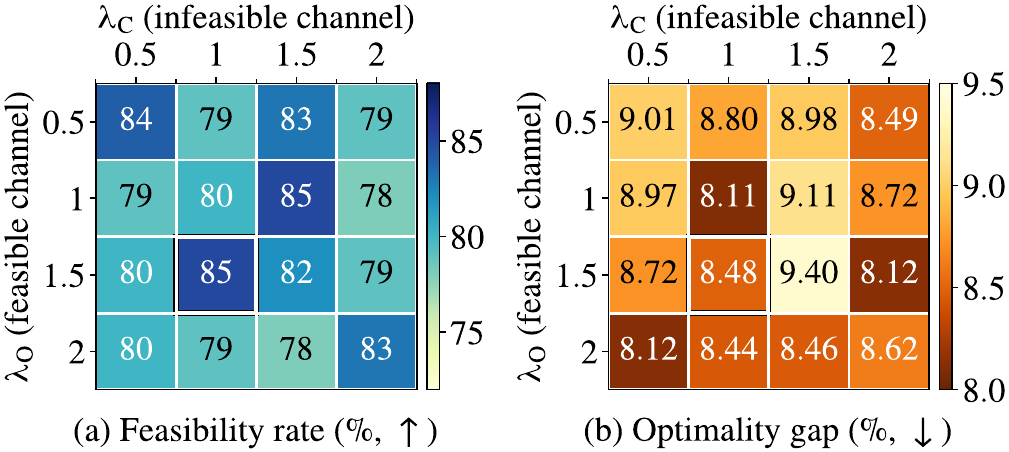}
\caption{Sensitivity of FAPO to the feasible-channel and infeasible-channel contrast coefficients on CVRP.}
\label{fig:coefficient_sensitivity}
\end{figure}

Figure~\ref{fig:coefficient_sensitivity} evaluates the sensitivity of FAPO to the feasible-channel coefficient \(\lambda_{\mathrm{O}}\) and the infeasible-channel coefficient \(\lambda_{\mathrm{C}}\) on CVRP. Each coefficient is varied over \(\{0.5,1,1.5,2\}\).
Figures~\ref{fig:coefficient_sensitivity}(a) and~\ref{fig:coefficient_sensitivity}(b) report the feasibility rate and optimality gap, respectively. Neither metric changes monotonically with either coefficient, indicating that increasing within-channel contrast does not consistently improve performance. The setting \(\lambda_{\mathrm{O}}=1.5\) and \(\lambda_{\mathrm{C}}=1\) ties for the highest feasibility rate while maintaining a competitive optimality gap, providing a favorable trade-off between the two metrics. We therefore use this shared setting throughout all experiments.

\section{Conclusion}
Inspired by the feasibility-before-optimality principle, we introduced FAPO, a Feasibility-Aligned Policy Optimization framework for end-to-end LLM-based CO solvers.
FAPO combines a dual-channel advantage scheme, which assigns positive advantages to feasible solutions and negative advantages to infeasible ones, with feasible target augmentation, which supplies positive training targets for all-infeasible groups. Across five NP-hard CO problems, FAPO improves greedy-decoding feasibility over LLMCoSolver on every problem and achieves the best overall feasibility among the compared LLM-based methods while maintaining competitive objective quality. With Best-of-\(8\) decoding, FAPO achieves \(100\%\) feasibility on all five problems.

A remaining limitation is that FAPO does not guarantee the feasibility of every solution sampled from the learned policy.
Future work could explore finer-grained constraint feedback to further strengthen the policy's intrinsic ability to generate feasible solutions.

\section*{Acknowledgments}
This work is supported by the National Natural Science Foundation of China (62472461), and the Guangdong Basic and Applied Basic Research Foundation (2025A1515010129).

The first author would like to thank Liao Peng and Jiang Xia for their support and valuable discussions.

\bibliography{aaai2027}

\clearpage
\appendix
\raggedbottom
\twocolumn[{%
  \hrule height 4pt
  \vskip 15pt
  \centering\fontsize{17}{18}\selectfont\bfseries
  \makebox[\textwidth][s]{Feasibility Before Optimality: Feasibility-Aligned Policy Optimization}\\
  \makebox[\textwidth][s]{for End-to-End LLM-Based Combinatorial Optimization~(Appendix)}\par
  \vskip 13pt
  \hrule height 1pt
  \vskip 14pt
}]
\section{Problem-Specific Constraint-Aware Rewards}
\label{app:task_rewards}

This section specifies the problem-specific constraint-aware reward \(R^{\mathrm C}\), which is used only to rank infeasible samples within the infeasible channel. The problem-level reward weights are adapted from LLMCoSolver~\cite{jiang2025llmcosolver}. For a parseable but infeasible solution, a larger \(R^{\mathrm C}\) indicates greater constraint satisfaction. This enables the infeasible channel to assign smaller-magnitude negative advantages to near-feasible samples and larger-magnitude negative advantages to more severely violating ones.

A response is parseable if the problem-specific parser can extract a structured candidate from the prescribed output format, following LLMCoSolver~\cite{jiang2025llmcosolver}. An unparseable response receives \(R^{\mathrm C}=0\). If parsing succeeds but the extracted candidate cannot be evaluated safely, it receives only the parsing credit of \(0.2\). The problem-specific definitions below ensure \(R^C\in[0,1)\) for every sample assigned to the infeasible channel, consistent with Section~\ref{sec:dual_channel}.

\paragraph{Traveling salesperson problem (TSP).}
TSP has two hard constraints: every node must be visited exactly once, and the route must return to its starting node. For a safely evaluable sequence \(r=(r_0,\ldots,r_{m-1})\), let \(c_j\) count visits to node \(j\) after removing the repeated final start node, if present. We define
\begin{equation}
v_{\mathrm{visit}}=\frac{1}{n}\sum_{j=0}^{n-1}|c_j-1|.
\end{equation}

Let \(v_{\mathrm{str}}^{\mathrm{TSP}}\) count structural violations caused by an empty route, a missing closing node, or invalid node identifiers. A parseable but infeasible tour receives the constraint-aware reward
\begin{equation}
R^{\mathrm C}_{\mathrm{TSP}}
=0.2+0.3\,\mathbf{1}[v_{\mathrm{str}}^{\mathrm{TSP}}=0]
+0.5\max\{0,1-v_{\mathrm{visit}}\}.
\label{eq:app_tsp_reward}
\end{equation}

\paragraph{Orienteering problem (OP).}
An OP solution is represented by a nonempty sequence \(r=(r_0,\ldots,r_{m-1})\). The sequence is required to start at depot \(0\). Each non-depot location may be visited at most once, and the resulting closed route must stay within travel budget (D). Its evaluated length is
\begin{equation}
L(r)=\sum_{t=1}^{m-1}d(r_{t-1},r_t)+d(r_{m-1},0),
\end{equation}
\begin{equation}
v_{\mathrm{dist}}
=\frac{\max\{0,L(r)-D\}}{D}.
\end{equation}
Let $v_{\mathrm{start}}=\mathbf 1[r_0\neq 0]$, and let \(v_{\mathrm{uniq}}\) count invalid identifiers and repeated visits. We define
\begin{equation}
q_{\mathrm{uniq}}=
\begin{cases}
1,&v_{\mathrm{uniq}}=0,\\
\max\{0,1-v_{\mathrm{uniq}}/\max(1,|r|)\},&\text{otherwise}.
\end{cases}
\end{equation}
A parseable infeasible route receives
\begin{align}
R^{\mathrm C}_{\mathrm{OP}}
={}&0.2+0.1\,\mathbf{1}[v_{\mathrm{start}}=0]
+0.2q_{\mathrm{uniq}}\nonumber\\
&+0.5\max\{0,1-v_{\mathrm{dist}}\}.
\label{eq:app_op_reward}
\end{align}

\paragraph{Capacitated vehicle routing problem (CVRP).}
For a set of routes \(\mathcal R\), let \(c_j\) be the visit count of customer \(j\in\{1,\ldots,n-1\}\), let \(q_j\) denote its demand, and let \(Q\) be the vehicle capacity. The normalized coverage violation and aggregate relative capacity violation are
\begin{equation}
\begin{aligned}
v_{\mathrm{cov}}^{\mathrm{CVRP}}
=\frac{1}{n-1}\sum_{j=1}^{n-1}|c_j-1|,
\\
v_{\mathrm{cap}}
=\sum_{r\in\mathcal R}\max\left\{0,\frac{\sum_{j\in r}q_j-Q}{Q}\right\}.
\end{aligned}
\end{equation}
The structural error count \(v_{\mathrm{str}}^{\mathrm{CVRP}}\) includes empty routes, routes that do not start and end at the depot, interior depot visits, and invalid identifiers. The constraint reward is
\begin{align}
R^{\mathrm C}_{\mathrm{CVRP}}
={}&0.2+0.1\,\mathbf{1}[v_{\mathrm{str}}^{\mathrm{CVRP}}=0]
\nonumber\\
&+0.6\max\{0,1-v_{\mathrm{cap}}\}\nonumber\\
&+0.1\max\{0,1-v_{\mathrm{cov}}^{\mathrm{CVRP}}\}.
\label{eq:app_cvrp_reward}
\end{align}

\paragraph{Maximum independent set (MIS) and minimum vertex cover (MVC).}
For either graph problem, \(v_{\mathrm{str}}\) is the number of invalid vertex identifiers plus duplicates in the generated list.
After discarding these entries, let \(S\subseteq V\) denote the resulting selected set.

\begin{equation}
\begin{aligned}
v_{\mathrm{conf}}
&=|\{(u,v)\in E:u,v\in S\}|,\\
v_{\mathrm{uncov}}
&=|\{(u,v)\in E:u,v\notin S\}|.
\end{aligned}
\end{equation}
The two rewards are
\begin{align}
R^{\mathrm C}_{\mathrm{MIS}}
&=0.2+0.1\,\mathbf{1}[v_{\mathrm{str}}=0]
\nonumber\\
&\quad+0.7\max\left\{0,1-\frac{v_{\mathrm{conf}}}{\max(1,|E|)}\right\},
\label{eq:app_mis_reward}\\
R^{\mathrm C}_{\mathrm{MVC}}
&=0.2+0.1\,\mathbf{1}[v_{\mathrm{str}}=0]
\nonumber\\
&\quad+0.7\max\left\{0,1-\frac{v_{\mathrm{uncov}}}{\max(1,|E|)}\right\}.
\label{eq:app_mvc_reward}
\end{align}
For MIS, the evaluator additionally treats \(S=\varnothing\) as an invalid output, although the empty set is independent in the graph-theoretic sense. Such an output is assigned \(R^{\mathrm C}=0.2\) and placed in the infeasible channel. This convention avoids assigning the maximum constraint score to an empty selected set while still allowing it to serve as a repair seed.

\section{Problem-Specific Input Prompts}
\label{app:input_prompts}

We use the text-attributed instance (TAI) representation introduced by \citet{tai} and adopted by LLMCoSolver~\cite{jiang2025llmcosolver}. All problems use the same Alpaca-style wrapper: the problem instruction and serialized instance follow the literal markers \texttt{\#\#\# Instruction:} and \texttt{\#\#\# Input:}, respectively, and the prompt ends with \texttt{\#\#\# Response:}.

For TSP, OP, and CVRP, each node is serialized with its coordinates, problem-specific scalar attributes when applicable, and its two Euclidean nearest neighbors. For MIS and MVC, the complete edge list is followed by up to two adjacent vertices of highest degree for each node, together with those neighbors' degrees. Evaluators recompute feasibility and objective values from the generated solution structure. Example TAIs, one for each problem, are shown below.

\begin{promptbox}{TSP}
\#\#\# Instruction: Solve the Traveling Salesman Problem (TSP) for the given list of 10 cities. Each city is represented as a node with coordinates (x, y). Identify the shortest route that visits every city exactly once and returns to the starting city. The input includes city coordinates, the 2 nearest neighbors for each city, and their respective distances. Provide the solution in the following format: 1. Route: List the nodes in the order they are visited. 2. Objective: The objective value (total travel distance).

\#\#\# Input: Node 0, coordinates: [282, 314], neighbors: [7: 204.0, 8: 221.7]; Node 1, coordinates: [788, 24], neighbors: [3: 265.0, 9: 441.4]; Node 2, coordinates: [904, 978], neighbors: [6: 113.9, 5: 182.0]; Node 3, coordinates: [523, 28], neighbors: [1: 265.0, 0: 374.0]; Node 4, coordinates: [68, 197], neighbors: [7: 97.6, 0: 243.9]...

\#\#\# Response:
\end{promptbox}

\begin{promptbox}{OP}
\#\#\# Instruction: Solve the Orienteering Problem with 12 nodes. Each node has (x, y) coordinates and a prize for visiting it. You must plan a route that starts at depot 0, collecting the maximum total prize possible, subject to a maximum route length T = 2542.4. You may visit a subset of nodes, but the total distance traveled must not exceed T. Provide the solution in the following format: 1. Route: The ordered list of visited nodes. 2. Objective: The objective value (summation of the collecting prizes).

\#\#\# Input: Node 0, coordinates: [31, 21], prize: 0, neighbors: [11: 208.4, 9: 382.4]; Node 1, coordinates: [815, 442], prize: 3, neighbors: [6: 166.9, 3: 183.1]; Node 2, coordinates: [39, 706], prize: 3, neighbors: [5: 271.5, 10: 387.8]; Node 3, coordinates: [755, 615], prize: 6, neighbors: [7: 115.0, 1: 183.1]...

\#\#\# Response:
\end{promptbox}

\begin{promptbox}{CVRP}
\#\#\# Instruction: Solve the Capacitated Vehicle Routing Problem (CVRP) with 10 customers and 1 depot (node 0). Each customer node has a demand. All vehicles have the same capacity 39. You must assign each customer to exactly one route and ensure that the sum of demands on each route does not exceed the vehicle capacity. Minimize the total distance traveled. The input includes city coordinates, the 2 nearest neighbors for each city, and their respective distances. Provide the solution in the following format: 1. A list of routes, each route as an ordered list of visited nodes (start/end at the depot). 2. Objective: The total distance of all routes.

\#\#\# Input: Node 0, coordinates: [488, 616], demand: 0, neighbors: [6: 69.4, 5: 186.0]; Node 1, coordinates: [685, 386], demand: 1, neighbors: [6: 257.1, 0: 302.8]; Node 2, coordinates: [23, 37], demand: 7, neighbors: [3: 112.7, 4: 400.1]; Node 3, coordinates: [108, 111], demand: 8, neighbors: [2: 112.7, 4: 335.2]; Node 4, coordinates: [30, 437], demand: 1, neighbors: [3: 335.2, 2: 400.1]...

\#\#\# Response:
\end{promptbox}

\begin{promptbox}{MIS}
\#\#\# Instruction: Given an undirected graph with 10 nodes (0..9) and edges specified below. For each node, we also provide up to 2 neighbors connected to it. Find a maximum independent set: the largest set of vertices where no two vertices share an edge. The input includes the edges of the graph and the top-2 neighbors for each node in format N[a,b,\#c,\#d], where a and b are the top-2 neighbors, \#c is degree of a, and \#d is degree of b. Format: 1. Set: The list of vertices in the maximum independent set. 2. Objective: The size of that set.

\#\#\# Input: Edges: [(0,1), (0,2), (0,5), (2,3), (2,4), (2,7), (2,9), (5,6), (5,8)]

N0:[2,5,\#5,\#3]; N1:[0,\#3]; N2:[0,3,\#3,\#1]; N3:[2,\#5]; N4:[2,\#5]; N5:[0,6,\#3,\#1]; N6:[5,\#3]; N7:[2,\#5]; N8:[5,\#3]; N9:[2,\#5]

\#\#\# Response:
\end{promptbox}

\begin{promptbox}{MVC}
\#\#\# Instruction: Given an undirected graph with 10 nodes (0..9) and edges specified below. For each node, we also provide up to 2 neighbors with the largest degrees. Find a minimum vertex cover: a smallest set of vertices such that every edge has at least one endpoint in this set. The input includes the edges of the graph and the top-2 neighbors for each node in format N[a,b,\#c,\#d], where a and b are the top-2 neighbors, \#c is degree of a, and \#d is degree of b. Format: 1. Set: The list of vertices in the minimum vertex cover. 2. Objective: The size of that set.

\#\#\# Input: Edges: [(0,1), (0,2), (0,3), (0,4), (0,5), (0,9), (5,6), (5,7), (5,8)]

N0:[5,1,\#4,\#1]; N1:[0,\#6]; N2:[0,\#6]; N3:[0,\#6]; N4:[0,\#6]; N5:[0,6,\#6,\#1]; N6:[5,\#4]; N7:[5,\#4]; N8:[5,\#4]; N9:[0,\#6]

\#\#\# Response:
\end{promptbox}

\begin{table*}[!t]
\centering
\caption{Stage-specific training and evaluation settings.}
\label{tab:app_training_config}
\small
\begin{adjustbox}{max width=\textwidth}
\begin{tabular}{@{}c@{\hspace{2.5em}}c@{\hspace{2.5em}}c@{}}
\toprule
SFT stage & RL stage & Evaluation stage \\
\midrule
\begin{tabular}[t]{@{}lr@{}}
Epochs & 1 \\
Per-device batch size & 4 \\
Gradient accumulation & 4 \\
Learning rate & \(2\times10^{-4}\) \\
Weight decay & 0.01 \\
LR schedule & Linear \\
Maximum sequence length & 20,000
\end{tabular}
&
\begin{tabular}[t]{@{}lr@{}}
Epochs & 1 \\
Batch size & 8 \\
Gradient accumulation & 4 \\
Learning rate & \(1\times10^{-6}\) \\
Weight decay & 0.01 \\
LR schedule & Linear \\
Warmup ratio & 0.05 \\
Maximum prompt length & 20,000 \\
Maximum completion length & 1,000 \\
Rollouts per prompt \(G\) & 8 \\
KL coefficient \(\beta\) & 0.05
\end{tabular}
&
\begin{tabular}[t]{@{}lr@{}}
Greedy decoding temperature & 0 \\
Best-of-\(N\) samples & \(N=8\) \\
Top-\(p\) threshold & 0.7
\end{tabular}
\\
\bottomrule
\end{tabular}
\end{adjustbox}
\end{table*}

\section{Experimental Settings}
\label{app:training_details}

Following LLMCoSolver~\cite{jiang2025llmcosolver}, we fine-tune Qwen2.5-7B separately for each problem using LoRA adapters. During SFT, the loss is computed only over response tokens, and sequence packing is disabled. Each problem-specific SFT checkpoint is then used to initialize the corresponding RL experiments.
We use the training datasets released with LLMCoSolver for all five problems. Each problem contains 500,000 SFT examples; the RL training sets contain 3,200 instances for TSP, OP, MIS, and MVC and 2,000 instances for CVRP. Table~\ref{tab:app_training_config} summarizes the remaining training and evaluation settings.

\section{Problem-Specific Repair and Improvement}
\small
\label{app:target_construction}
FTA uses lightweight problem-specific repair operators inspired by those in FALCON~\cite{liu2026falcon}, but for a different purpose. FALCON applies its repair layer during inference as part of a pipeline that guarantees feasible outputs, whereas FTA applies bounded repair followed by local improvement only during training to construct auxiliary feasible targets.

\paragraph{TSP.}
The repair procedure scans the generated route, discarding invalid entries and duplicate occurrences while retaining the first occurrence of each valid city. If the resulting sequence is empty, node \(0\) initializes the cycle. Each missing city \(v\) is then inserted into the edge \((a,b)\) that minimizes \(d(a,v)+d(v,b)-d(a,b)\). The resulting tour is rotated to start at node \(0\) and closed by appending \(0\). Finally, best-improvement 2-opt moves~\cite{opt} are applied until no improving move remains or the move budget is exhausted, with every move preserving a valid Hamiltonian cycle.

\paragraph{OP.}
Invalid identifiers and repeated locations are first removed. All route-length calculations include the return edge to depot \(0\). While the closed-route length exceeds the distance budget, we remove the non-depot location with the smallest ratio of prize to marginal distance saved by its removal; the route may be reduced to \([0]\) if necessary.
For a successfully repaired route, improvement performs at most \(H\) outer rounds. Each round applies best-improvement 2-opt until no length-reducing move remains, followed by at most one feasible insertion of an unvisited positive-prize location, selected by the largest prize-to-insertion-cost ratio~\cite{gunawan2018iterated}. The process stops when a round makes no change or \(H\) rounds have been completed. The improved route is retained only if its collected prize is strictly greater than that of the repaired route; otherwise, the repaired route is retained.

\paragraph{CVRP.}

The operator first normalizes malformed routes so that each starts and ends at the depot, removing any interior depot occurrences. Duplicate customer occurrences are then removed so as to minimize the resulting route length, and each missing customer is inserted at the capacity-feasible position with the smallest distance increase.
For an overloaded route, relocating a customer is admissible only if its removal alone eliminates the source-route overload and another existing route has sufficient residual capacity to receive it. Among all admissible relocations, the one with the smallest total distance increase is selected. A successfully repaired solution is further improved using capacity-preserving best-improvement \(\mathrm{SWAP}^{*}\) moves~\cite{SWAP}.

\paragraph{MIS.}
The generated list is canonicalized into a set S of valid vertices. If S is empty, a minimum-degree vertex of the original graph is first added. While S contains a conflict edge, the endpoint with the larger degree in the subgraph induced by S is removed. Improvement then greedily adds unselected vertices having no neighbor in S until S becomes maximal or the improvement budget is exhausted~\cite{andrade2012fast}.

\paragraph{MVC.}
Starting from the canonicalized set, repair repeatedly adds an unselected vertex covering the largest number of currently uncovered edges until all edges are covered. Improvement then repeatedly removes a selected vertex whenever its deletion preserves edge coverage, until no such vertex remains~\cite{cai2015balance}.

Across problems, repair applies at most \(B=10\) accepted task-specific edits, and improvement accepts at most \(H=200\) feasibility-preserving objective-improving moves. The resulting candidate is retained as an auxiliary target only if the problem-specific evaluator verifies its feasibility; otherwise, it is discarded.

\section{Domain-Specific Baselines}
\label{app:domain_baselines}

Table~\ref{tab:scale} compares FAPO with domain-specific baselines. The baseline results and descriptions are adopted from LLMCoSolver~\cite{jiang2025llmcosolver}. 
Table 2 uses a larger test set than Table 1. Within each size group, Gap is averaged only over instances for which the solver returns a feasible solution, whereas Gap@\(K\) is the fraction of all test instances in the group for which the solver returns a feasible solution with a gap below \(K\%\).
For TSP, the baselines are OR-Tools~\cite{Domain-Specific_baseline_1}, nearest neighbor (NN), farthest insertion (FI), and ant colony optimization (ACO)~\cite{Domain-Specific_baseline_2}.
For OP, they are Greedy, greedy insertion (GI), the Tsiligirides heuristic (Tsili)~\cite{Domain-Specific_baseline_3}, and ACO.
For CVRP, they are OR-Tools, the sweep clustering (Sweep), parallel savings (PS), and ACO.
For MIS, Greedy is a minimum-degree construction heuristic, whereas Degree is a degree-based addition heuristic.
For MVC, Approx~\cite{Domain-Specific_baseline_4} is a local-ratio approximation, Greedy repeatedly selects a maximum-degree vertex, and Degree removes vertices while preserving edge coverage.

\section{CVRPLib Evaluation}
\label{app:cvrplib}
We additionally compare FAPO with LLMCoSolver on eight CVRPLib benchmark instances ranging from 21 to 101 nodes. As shown in Table~\ref{tab:app_cvrplib}, FAPO achieves a lower optimality gap on all eight instances, with the average gap decreasing from 8.8237\% for LLMCoSolver to 6.9418\% for FAPO.

\begin{table}[!htb]
\small
\centering
\caption{Optimality gap (\%) on selected CVRPLib instances; lower is better.}
\label{tab:app_cvrplib}
\begin{adjustbox}{max width=\columnwidth}
\begin{tabular}{lcc}
\toprule
Instance & LLMCoSolver & FAPO \\
\midrule
P-n21-k2   & 0.9790 & \textbf{0.3734} \\
E-n22-k4   & 7.1128 & \textbf{6.5420} \\
A-n37-k5   & 7.1092 & \textbf{6.6969} \\
A-n69-k9   & 17.4997 & \textbf{10.6872} \\
P-n76-k4   & 9.5808 & \textbf{9.4626} \\
P-n101-k4  & 11.2315 & \textbf{10.9187} \\
E-n101-k8  & 7.7559 & \textbf{7.2358} \\
M-n101-k10 & 9.3207 & \textbf{3.6176} \\
\midrule
Average     & 8.8237 & \textbf{6.9418} \\
\bottomrule
\end{tabular}
\end{adjustbox}
\end{table}

\end{document}